\documentclass[10pt,twocolumn,letterpaper]{article}

\usepackage[pagenumbers]{cvpr}

\usepackage{graphicx}
\usepackage{amsmath}
\usepackage{amssymb}
\usepackage{amsthm}
\usepackage{booktabs}
\usepackage{multirow}
\usepackage{enumitem}
\usepackage{pgfplots}
\pgfplotsset{compat=1.16}
\usepackage[utf8]{inputenc}
\usepackage[T1]{fontenc}

\definecolor{cvprblue}{rgb}{0.21,0.49,0.74}
\usepackage[pagebackref,breaklinks,colorlinks,allcolors=cvprblue]{hyperref}
\usepackage[capitalize]{cleveref}

\newtheorem{proposition}{Proposition}
\AtBeginDocument{%
\crefname{section}{Section}{Sections}
\Crefname{section}{Section}{Sections}
\crefname{table}{Table}{Tables}
\Crefname{table}{Table}{Tables}
\crefname{figure}{Figure}{Figures}
\Crefname{figure}{Figure}{Figures}
\crefname{subfigure}{Figure}{Figures}
\Crefname{subfigure}{Figure}{Figures}
\crefname{proposition}{Proposition}{Propositions}
\Crefname{proposition}{Proposition}{Propositions}}

\def\confName{CVPR}
\def\confYear{2027}

\title{Equal Importance, Not Equal Area: Quantile Tokenization for Vision Backbones}

\author{Shicheng Yin$^{1*}$\quad Kaixuan Yin$^{1*}$\quad Weixing Chen$^{1}$\quad Yongsen Zheng$^{2}$\quad Yang Liu$^{1,3\dagger}$\\
$^{1}$Sun Yat-sen University\quad $^{2}$Nanyang Technological University\quad $^{3}$X-Era AI Lab\\
{\small \{yinshch5, yinkx3, chenwx228\}@mail2.sysu.edu.cn,\ \ liuy856@mail.sysu.edu.cn}\\
{\small Code: \href{https://github.com/HCPLab-SYSU/DART}{\textcolor{black}{github.com/HCPLab-SYSU/DART}}}}

\begin{document}
\maketitle
{\let\thefootnote\relax\footnotetext{$^{*}$Equal contribution.\quad $^{\dagger}$Corresponding author.}}

\begin{abstract}
Standard vision tokenizers partition an image into patches of equal area, spending as much budget on background as on detail. EquiTok replaces equal area with equal importance: a lightweight scorer on frozen ImageNet-pretrained MobileNetV3 features predicts an importance map, and inverting its piecewise-linear CDF at uniform quantiles yields exactly $N$ equal-importance tokens with closed-form gradients and the standard grid as the uniform case, leaving the backbone unchanged with positional encodings sampled at token centers. EquiTok-Grid applies this quantile layer to axis marginals, whereas EquiTok-Flow cuts adaptive rows and applies it globally across resampled, concatenated rows. At 196 tokens, EquiTok improves all five tested self-attention and state-space backbones by +0.8 to +1.6 Top-1 without changing their architecture or recipe. DeiT regions are read from a $448 \times 448$ source, yet controls gain +1.0 on the baseline's $224 \times 224$ source pixels and +0.6 at matched parameters, while a $448 \times 448$ source under uniform allocation gives no gain. Under matched long-sequence fine-tuning against the 576-token DeiT-S grid, EquiTok comes within 0.1 percentage points with 288 tokens at 46\% of its FLOPs and exceeds it with 392 at 65\%, running at 1.94$\times$ and 1.38$\times$ its measured throughput. Applied to video as is, the image-trained scorer also improves SSv2 classification with half the tokens.
\end{abstract}

\section{Introduction}
\label{sec:intro}

\begin{figure*}[t]
  \centering
  \includegraphics[width=\textwidth]{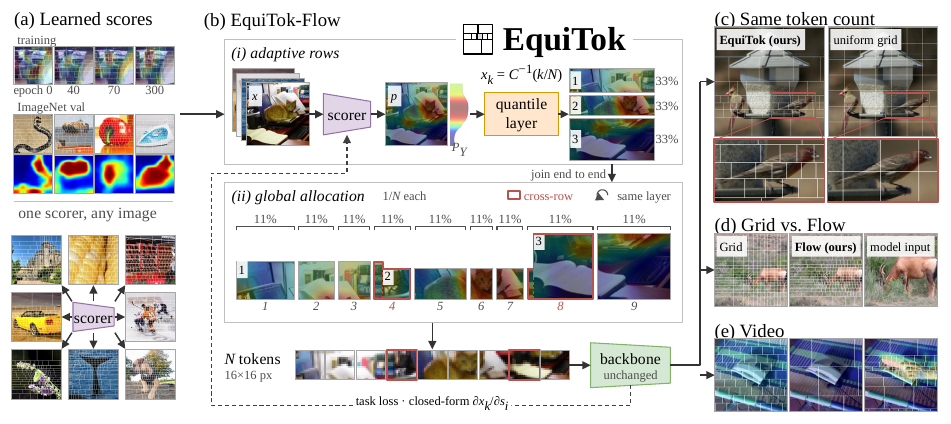}
  \caption{Equal-importance partition (left) versus the uniform grid (right) at the same token count. Finer regions fall on the bird, and low-information background is merged into larger regions.}
  \label{fig:vis0}
\end{figure*}

Vision transformers~\cite{dosovitskiy2021vit} and state-space backbones~\cite{zhu2024vim} begin by slicing an image into a uniform grid of equal-area patches. Natural images, however, do not spread information uniformly across space (\cref{fig:vis0}): a bird's eye costs the same budget as the blank sky behind it. The backbone cannot undo this choice---detail averaged into a patch is lost, and a token spent on sky is carried through all later layers. The same front-end decision sits before CLIP~\cite{radford2021clip}, LLaVA~\cite{liu2023llava}, and DiT~\cite{peebles2023dit}, and grows expensive at high resolution, where background multiplies its tokens too. Prior work that adapts visual computation gives up at least one property of the standard patch interface (\cref{tab:families}): pruning and merging~\cite{bolya2023tome} only subtract from the grid; discrete regions~\cite{ronen2023quadformer} lose gradients, while continuous relaxations~\cite{aasan2025dht} emit ragged sequences; saliency warps~\cite{zheng2019tasn} output a warped raster; and redesigned backbones~\cite{liu2021swin} change the architecture. We instead seek a front end that forms content-adaptive regions and hands an unchanged backbone a fixed-length, ordered, differentiable token sequence.

EquiTok replaces equal area with equal importance at a fixed sequence length $N$. A light scorer on frozen ImageNet-pretrained MobileNetV3~\cite{howard2019mobilenetv3} features predicts a positive score map. Treating normalized scores as a piecewise-constant density, EquiTok places token boundaries at uniform quantiles $q_k = k/N$ by inverting the resulting piecewise-linear CDF. This quantile layer partitions its input into $N$ ordered intervals of mass $1/N$ with closed-form derivatives, recovers the fixed grid under uniform scores, and leaves every boundary placement on the score-map lattice reachable along an axis (\cref{prop:quantile,prop:nolossy}).

We lift this 1D layer to images in two variants. EquiTok-Grid inverts horizontal and vertical marginal CDFs independently to build a rectilinear Cartesian-product lattice for hierarchical backbones~\cite{liu2021swin}. Because a separable lattice forces all rows to share column boundaries, our main variant, EquiTok-Flow, first cuts adaptive rows and then applies the quantile layer once to the resampled, concatenated rows. Each row thus gets separate column boundaries, and each region is resampled from the original image before projection and center-sampled positional encoding.

At 196 tokens on ImageNet-1K~\cite{deng2009imagenet}, replacing only the tokenizer improves all five tested attention and state-space backbones under their official recipes (+0.8 to +1.6 Top-1) and, with the frozen DeiT scorer, lifts LoRA-tuned DINOv3~\cite{simeoni2025dinov3,hu2022lora} ViT-S (+0.4) and ViT-L (+0.5). Ground-truth boxes show what the scorer learned: foreground tokens are 34\% smaller than background tokens, their surplus over the grid grows as objects shrink, and on textures the partition returns to a near-uniform grid.

Our main contributions are:
\begin{itemize}[leftmargin=*,itemsep=1pt,topsep=2pt]
  \item A tokenization scheme that divides a fixed budget into equal quantiles of a learned importance distribution, recovering the patch grid in the uniform case.
  \item EquiTok, which forms regions inside the tokenizer by inverting a predicted piecewise-linear CDF in closed form with fixed-length output and analytic gradients, and whose EquiTok-Flow variant assigns each row independent column boundaries---an allocation no separable saliency warp can express---while keeping the backbone architecture and loss unchanged.
  \item Controlled ablations isolating the gain from source pixels and model parameters, together with same-recipe compute savings verified by hardware throughput.
\end{itemize}

\section{Related Work}
\label{sec:related}

\begin{table*}[t]
  \centering
  \small
  \caption{Families of token allocation. ``Kept'' asks whether a standard flat-sequence backbone runs unchanged.}
  \label{tab:families}
  \begin{tabular}{@{}llllll@{}}
    \toprule
    Family & Examples & Decided & Gradient & Fixed length & Kept \\
    \midrule
    Fixed grid & ViT, DeiT, Vim & never & n/a & yes & yes \\
    Hierarchical & PVT, Swin & in backbone & n/a & yes & no \\
    Pruning, merging & DynamicViT, ATS, ToMe & after grid & varies & varies & yes \\
    Discrete regions & quadtree, superpixel & front end & none & no & yes \\
    Relaxed regions & MSViT, $\partial$HT & front end & surrogate & no & yes \\
    Deformable patches & DPT & patch stage & analytic & yes & no \\
    Saliency warps & Zoom, TASN, LZU & front end & analytic & raster & yes \\
    Superpixel redesign & SPFormer & in backbone & soft & yes & no \\
    \midrule
    EquiTok-Grid & ours & front end & analytic & yes & yes \\
    EquiTok-Flow & ours & front end & analytic & yes & yes \\
    \bottomrule
  \end{tabular}
\end{table*}

\paragraph{Fixed grids, pyramids, and in-network reduction.} Hierarchical models such as PVT~\cite{wang2021pvt} and Swin~\cite{liu2021swin} merge patches on a fixed, content-blind schedule, giving up the flat-sequence interface of ViT~\cite{dosovitskiy2021vit}. In-network reduction keeps the flat backbone but only subtracts from the initial grid: DynamicViT~\cite{rao2021dynamicvit}, A-ViT~\cite{yin2022avit}, IA-RED$^2$~\cite{pan2021iared2}, and EViT~\cite{liang2022evit} learn to drop grid tokens, differentiable top-$K$ selection~\cite{cordonnier2021dps} picks a patch subset, ToMe~\cite{bolya2023tome} merges similar tokens, and ATS~\cite{fayyaz2022ats} retains grid tokens via inverse transform sampling of their significance. While ATS and EquiTok both invert a CDF, ATS selects among existing grid tokens—so detail averaged within a patch stays lost—whereas EquiTok inverts a spatial CDF to construct regions, improving accuracy at an unchanged token count.

\paragraph{Adaptive region and superpixel tokenizers.} Discrete partitions via quadtrees~\cite{ronen2023quadformer}, graph clustering~\cite{aasan2024spit}, and watershed segmentation~\cite{chen2025subobject} build content-adaptive regions, but their non-differentiable splits cannot be trained end to end with the backbone. Relaxed region tokenizers provide gradients without fixing sequence length: MSViT~\cite{havtorn2023msvit} uses Gumbel-Softmax and $\partial$HT~\cite{aasan2025dht} a mean-injection surrogate close to straight-through estimation; both emit variable-length sequences, cutting $\partial$HT to $0.40\times$ the throughput of DeiT-S. Coarse-to-fine cascades also vary length: DVT~\cite{wang2021dvt} adds finer grids only for hard images, and CF-ViT~\cite{chen2023cfvit} re-splits informative coarse patches in a second backbone pass. Other fixed-length methods lack a tiling: spatial transformers~\cite{jaderberg2015stn} learn one global warp per image, FlexiViT~\cite{beyer2023flexivit} changes patch size per image rather than by content, and deformable patches~\cite{chen2021dpt} and progressive sampling~\cite{yue2021psvit} predict sampling locations directly, so regions may overlap or leave gaps with no defined token share. SPFormer~\cite{mei2025spformer} instead adds content awareness via a dual-branch backbone redesign with iterative cross-attention. TokenLearner~\cite{ryoo2021tokenlearner} and Perceiver~\cite{jaegle2021perceiver} pool features into a small fixed set of latent tokens, which gives up the spatial tiling that location-sensitive tasks rely on.

\paragraph{Saliency warps and quantile tokenization.} CNN saliency samplers deform the input so salient areas occupy more of a fixed raster~\cite{recasens2018zoom,marin2019downsampling,thavamani2023zoomunzoom,zheng2019tasn}: kernel-based grids~\cite{recasens2018zoom,thavamani2023zoomunzoom} track saliency only approximately, whereas TASN~\cite{zheng2019tasn} inverts separable marginal CDFs like EquiTok-Grid. All four output resampled pixels on a fixed raster. EquiTok instead emits image regions as tokens, passes their coordinates to the backbone, leaves inference token counts free, and in EquiTok-Flow gives each row independent column boundaries that no separable warp expresses. Mathematically, equidistribution places knots so each interval holds equal mass of a known monitor function~\cite{deboor1974good}, and a marginal quantile followed by conditional quantiles defines the Knothe-Rosenblatt rearrangement~\cite{rosenblatt1952remarks,knothe1957contributions}. Whereas both assume a given density, EquiTok predicts it with a network and shapes it through the quantile map under the task loss.

\section{Method}
\label{sec:method}

\subsection{From Regions to Densities}
\label{sec:densities}

A tokenizer maps an image to $N$ ordered regions. Predicting discrete splits removes gradients, while predicting coordinates directly lets regions overlap, leave gaps, or reorder. EquiTok instead predicts a score map, builds an allocation distribution from it, and takes token boundaries from its quantiles, so consecutive token intervals $I_1,\dots,I_N$ of the normalized allocation density $p$ in the quantile coordinate carry equal importance:
\begin{equation}
  \int_{I_k} p = \frac{1}{N}, \quad k = 1,\dots,N.
  \label{eq:equal}
\end{equation}
EquiTok-Grid forms this allocation as the product of its axis distributions, whereas EquiTok-Flow uses the distribution along the resampled, concatenated rows (\cref{sec:2d}). A uniform density recovers the equal-area grid. Along an axis, every ordered boundary placement on the score-map lattice remains reachable (\cref{prop:nolossy}), and the task loss learns which partition to use.

\subsection{Differentiable Quantile Layer}
\label{sec:quantile}

\begin{figure*}[t]
  \centering
  \begin{subfigure}[b]{0.30\textwidth}
    \centering
    \includegraphics[width=1.08\linewidth]{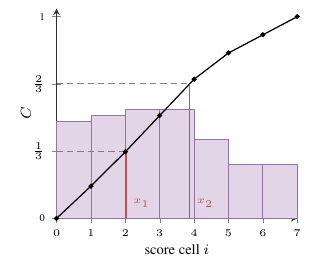}
    \caption{1D quantile layer. Bars: scores $s_i$; curve: their CDF $C$.}
    \label{fig:quantile_computation}
  \end{subfigure}
  \hfill
  \begin{subfigure}[b]{0.62\textwidth}
    \centering
    \includegraphics[width=\textwidth]{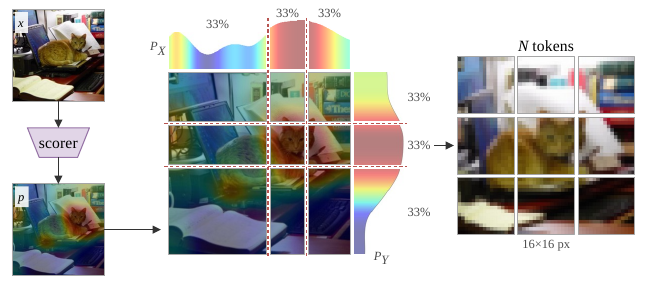}
    \caption{EquiTok-Grid partitioning.}
    \label{fig:dart_grid_viz}
  \end{subfigure}
  \caption{Our core differentiable partitioning mechanism. \textbf{(a)} Boundaries for a 1D distribution are found by inverting its piecewise-linear CDF at uniform quantiles; with $N = 3$, $x_1$ and $x_2$ are where $C$ reaches 1/3 and 2/3 (Eq.~\ref{eq:quantile}), so each of the three intervals holds one third of the mass. \textbf{(b)} EquiTok-Grid applies this 1D algorithm independently to the horizontal and vertical marginals of the 2D score map, shown overlaid on the image.}
  \label{fig:partition_mechanism}
\end{figure*}

We first formulate the quantile layer in one dimension (\cref{fig:quantile_computation}). For a discrete distribution $S = \{s_0, \dots, s_{L-1}\}$ with $s_i > 0$ and $\sum_i s_i = 1$, a piecewise-constant density $f(x) = s_{\lfloor x \rfloor}$ on $[0, L)$ defines a continuous, strictly increasing, piecewise-linear CDF $C(x) = \int_0^x f(t)\,dt$ with $C(j) = \sum_{i<j} s_i$. Partitioning $[0, L)$ into $N$ intervals $I_k = [x_{k-1}, x_k)$ (Eq.~\ref{eq:equal}) places boundaries at uniform quantiles $q_k = k/N$. For $C(j) \le q_k < C(j+1)$, inverting $C$ gives
\begin{equation}
  x_k = C^{-1}(q_k) = j + \frac{q_k - C(j)}{s_j}.
  \label{eq:quantile}
\end{equation}

\begin{proposition}
\label{prop:quantile}
For any positive normalized $S = \{s_0, \dots, s_{L-1}\}$, the boundaries $x_k$ in Eq.~\ref{eq:quantile} satisfy:
(i) \emph{Equal mass:} each interval $I_k = [x_{k-1}, x_k)$ has mass $1/N$;
(ii) \emph{Ordered tiling:} $0 = x_0 < x_1 < \dots < x_N = L$, so $I_1, \dots, I_N$ tile $[0, L)$ without gaps, overlaps, or empty tokens;
(iii) \emph{Uniform grid:} if $s_i = 1/L$, then $x_k = kL/N$, the fixed grid;
(iv) \emph{Analytic gradients:} taking the normalized $s_i$ as inputs, $\partial x_k/\partial s_i = -1/s_j$ for $i < j$, $-(x_k - j)/s_j$ for $i = j$, and $0$ for $i > j$, and gradients reach raw scores through normalization by the chain rule.
\end{proposition}

\begin{proposition}
\label{prop:nolossy}
For any integer lattice boundaries $0 = b_0 < b_1 < \dots < b_N = L$, the scores $s_i = 1/(N(b_k - b_{k-1}))$ for $b_{k-1} \le i < b_k$ are positive, sum to $1$, and yield $x_k = b_k$ under Eq.~\ref{eq:quantile}.
\end{proposition}

\noindent\emph{Proofs.} (i) $C(x_k) - C(x_{k-1}) = q_k - q_{k-1} = 1/N$. (ii) Every $s_i > 0$, so $C$ increases strictly from $C(0) = 0$ to $C(L) = 1$. (iii) Uniform scores give $C(j) = j/L$, so $x_k = kL/N$. (iv) Differentiate Eq.~\ref{eq:quantile}. For \cref{prop:nolossy}, each block $[b_{k-1}, b_k)$ carries mass $1/N$, so $C(b_k) = k/N$. \hfill$\square$

Because the scorer's sigmoid (\cref{sec:scorer}) keeps $s_i > 0$, (i) and (ii) hold throughout training: gradient descent shifts boundaries freely without penalties or projections, and nothing is dropped since wider tokens cover low-importance regions. Property (iv) yields a closed-form Jacobian—without temperature, sampling, or straight-through estimators—receiving task-loss gradients via bilinear resampling of region pixels. These derivatives exist everywhere except when $q_k$ crosses a cell edge, where $x_k$ stays continuous like a ReLU kink; raw-score gradients also pass through the sum-to-one normalization and sigmoid. The $1/s_j$ factor is large only when $q_k$ lands in a low-mass cell, where a small mass shift sweeps the boundary across a nearly empty stretch, and score maps sharpen gradually during training (\cref{fig:training_dynamics}). Finally, by (iv), each boundary depends on all mass to its left ($i \le j$), so the loss trades regions against one another.

\subsection{From One Dimension to the Image}
\label{sec:2d}

We extend Eq.~\ref{eq:quantile} to a normalized 2D score map $\{\tilde{s}_{i,j}\}$ in two ways. \textbf{EquiTok-Grid} forms a separable partition by summing $\{\tilde{s}_{i,j}\}$ along rows and columns into marginals $P_Y$ and $P_X$. Applying Eq.~\ref{eq:quantile} independently to $P_Y$ ($N_h$ intervals) and $P_X$ ($N_w$ intervals) yields an $N_h{\times}N_w$ rectilinear lattice (\cref{fig:dart_grid_viz}), preserving the grid topology required by hierarchical backbones such as Swin~\cite{liu2021swin}. This realizes the product density $p(x,y)=P_X(x)P_Y(y)$, giving each cell allocation mass $1/(N_hN_w)$ under a product measure distinct from the 2D score map. However, because all rows share column boundaries, a salient object in one row narrows that column across the full image height, spending tokens on background above and below it.

\begin{figure}[t]
  \centering
  \includegraphics[width=\linewidth]{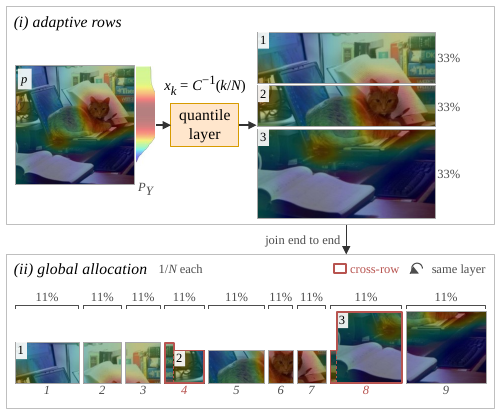}
  \caption{The EquiTok-Flow process. The partitioning algorithm is applied sequentially: first to create adaptive horizontal rows, and then to globally allocate tokens across all rows.}
  \label{fig:split}
\end{figure}

\textbf{EquiTok-Flow}, our main method (simply EquiTok below), removes this separable constraint by applying the quantile layer sequentially (\cref{fig:split,alg:dart_pseudocode}). In Stage~1, applying Eq.~\ref{eq:quantile} to $P_Y$ partitions the image into $N_h$ horizontal rows of adaptive height. In Stage~2, $\{\tilde{s}_{i,j}\}$ is resampled by these row heights into a virtually flattened 1D strip of $N_h$ concatenated rows and renormalized. Inverting the strip's CDF at quantiles $q_k=k/N$ partitions it into $N=N_hN_w$ contiguous intervals, each holding $1/N$ of the importance mass (Eq.~\ref{eq:equal}). The two stages play distinct roles: Stage~1 uses equal shares of $P_Y$ only to set row heights, while Stage~2 assigns tokens equal shares of the resampled strip. First-stage row masses do not constrain Stage~2, and no row has a fixed token quota: each row gets separate column boundaries, so a dense region can receive both a shorter row and more tokens globally, refining horizontally where already refined vertically. The design aim is forming compact, roughly square local regions across sparse and dense content rather than forcing a fixed quota per row. Intervals can cross row junctions as budget flows between rows (tokens 4 and 8 in \cref{fig:split}). The ordered sequence retains the scan order used by state-space backbones, with analytic gradients (\cref{prop:quantile}(iv)) and the fixed grid as the uniform case. \cref{fig:pseudo} gives the whole tokenizer as pseudocode.

\begin{figure}[t]
\scriptsize
\begin{verbatim}
def equitok_flow(x, scorer, pos_embed, N_h, N_w):
    p = normalize(scorer(x))           # sigmoid, sum to 1
    y_edges = inverse_cdf(p.sum(-1), arange(1, N_h) / N_h)
    rows = diff(y_edges, prepend=0, append=H)    # stage 1
    strip = resample_1d_by_grid(p.flatten(1), rows) # stage 2
    strip = strip / strip.sum(-1, keepdim=True)
    N = N_h * N_w
    edges = inverse_cdf(strip, arange(1, N) / N)
    patches = sample_patches(x, rows, edges, (16, 16))
    pos = transform_pos_embed(pos_embed, rows, edges)
    return proj(patches) + pos
\end{verbatim}
\vspace{-6pt}
\caption{EquiTok-Flow tokenizer; \texttt{inverse\_cdf} evaluates Eq.~\ref{eq:quantile} (full code in \cref{sec:pseudo}).}
\label{fig:pseudo}
\end{figure}

\subsection{Score Prediction Network}
\label{sec:scorer}

The scorer extracts spatial features with frozen early layers of an ImageNet-pretrained MobileNetV3~\cite{howard2019mobilenetv3} (Small[:11] for DeiT-Ti, Small[:13] for Vim-Ti and VideoMamba-Ti, Large[:15] for DeiT-S, and Large[:17] for Vim-S). A trainable MLP head maps these features to a single-channel score map $\{s_{i,j}\}$; on DeiT-Ti, the frozen extractor adds $\sim$1M parameters and the trainable head is under 2\% of total parameters. Applying a sigmoid keeps every score positive, and per-sample normalization by their sum to 1 yields the 2D distribution $\{\tilde{s}_{i,j}\}$.

\subsection{Token Construction and Positions}
\label{sec:tokens}

Sampling operates on the virtually flattened strip (\cref{sec:2d}): the adaptive rows are resampled to a shared height and concatenated end to end. Each final quantile interval is contiguous on this strip even across a row junction, taking its first part from the preceding row's tail and its second from the next row's start. Each full interval is resampled onto a regular $16\times16$ patch by bilinear interpolation—sampling small foreground intervals densely while summarizing large background ones—and linearly projected.

Token centers are computed at the interval midpoints in these strip coordinates, and positional encodings undergo the same coordinate transformation: a learnable low-resolution map ($H_{pe}\times W_{pe}\times D$) transforms alongside the rows and is bilinearly sampled at each center; for RoPE~\cite{su2024roformer}, the computed centers feed directly into the rotary formula (\cref{sec:dino_details}) with no frequency parameter changed. The backbone thus receives each token's content and center, while token extent appears only through the resampled content's scale. Because the interval is contiguous on the strip, its midpoint lies on the token's own content, in the longer of its two parts when it crosses a junction, so position and content are read through the same mapping. Training uses standard cross-entropy without allocation labels or auxiliary losses, with gradients flowing through resampling and boundaries. Because $N$ is only an argument to Eq.~\ref{eq:quantile}, trained models accept other—including non-square—token counts at inference.

\subsection{Application to Video}
\label{sec:video}

\begin{figure}[t]
  \centering
  \includegraphics[width=0.82\linewidth]{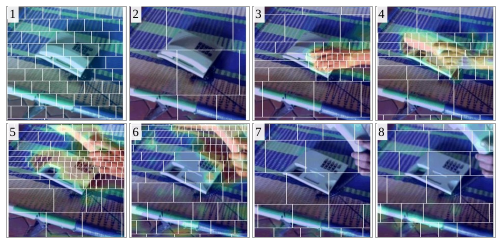}
  \caption{Patch partitioning on an example from the SSv2 dataset~\cite{goyal2017something}.}
  \label{fig:vis3}
\end{figure}

EquiTok extends to video by vertically stacking frames into a composite image, so the same partition allocates one budget across space and time. We reuse the image-experiment scorer weights as is on feature differences between adjacent frames, encoding a static object densely when it first appears and sparsely thereafter (\cref{fig:vis3}).

\section{Experiments}
\label{sec:exp}

\subsection{Experimental Setup}
\label{sec:setup}

We evaluate EquiTok on ImageNet-1K (ILSVRC-2012)~\cite{deng2009imagenet} Top-1 accuracy across DeiT~\cite{touvron2021deit} (where the methods of \cref{tab:dynamic_comparison} report) and the state-space~\cite{gu2024mamba} backbones Vision Mamba~\cite{zhu2024vim} and VideoMamba-Ti~\cite{li2024videomamba}, plus ADE20k~\cite{zhou2017ade20k} segmentation using Swin-T~\cite{liu2021swin} with UPerNet~\cite{xiao2018upernet}.

Each model follows its official hyperparameters, including long-sequence fine-tuning for Vim-S and VideoMamba-Ti. Because DeiT-S lacks an official long-sequence recipe, we set one (\cref{sec:recipe}): 30 epochs, learning rate $5\times10^{-6}$, weight decay $10^{-8}$, no warmup, and a step schedule with decay rate 1 (constant learning rate). Training runs on eight A100 GPUs, with speed timed on an RTX 3090. Every token is resampled to $16\times16$, so at the standard 196-token budget the backbone always receives $196\times256=50{,}176$ pixels, as many as a $224 \times 224$ fixed grid; DeiT models read regions from a $448 \times 448$ source image. EquiTok FLOPs include the scorer.
\subsection{Fixed-Budget Gains Across Backbones}
\label{sec:fixed}

\begin{table}[t]
  \centering
  \small
  \caption{Accuracy at the standard 196-token budget (baseline $\to$ EquiTok). Top: each backbone trained with its official recipe; EquiTok's DeiT rows read region pixels from a $448 \times 448$ source, and from the baseline's own $224 \times 224$ source DeiT-Ti gains +1.0 (\cref{tab:isolate}). Bottom: DINOv3 with LoRA and the frozen DeiT-trained scorer; backbone parameters.}
  \label{tab:standard_gains}
  \setlength{\tabcolsep}{2.5pt}
  \resizebox{\linewidth}{!}{%
  \begin{tabular}{@{}lcccl@{}}
    \toprule
    Backbone & Params & FLOPs & Baseline & + EquiTok \\
    \midrule
    DeiT-Ti & 6M$\to$7M & 1.26G$\to$1.32G & 72.2 & 73.8 (+1.6) \\
    DeiT-S & 22M$\to$24M & 4.61G$\to$4.84G & 79.8 & 80.6 (+0.8) \\
    Vim-Ti & 7M$\to$8M & 1.60G$\to$1.68G & 76.1 & 77.2 (+1.1) \\
    Vim-S & 26M$\to$29M & 5.30G$\to$5.55G & 80.5 & 81.5 (+1.0) \\
    VideoMamba-Ti & 7M$\to$8M & 1.08G$\to$1.15G & 76.9 & 78.2 (+1.3) \\
    \midrule
    DINOv3 ViT-S & 21M & - & 80.2 & 80.6 (+0.4) \\
    DINOv3 ViT-L & 300M & - & 85.4 & 85.9 (+0.5) \\
    \bottomrule
  \end{tabular}}
\end{table}

We attach the frozen DeiT-trained scorer to self-supervised DINOv3~\cite{simeoni2025dinov3} fine-tuned with rank-8 LoRA~\cite{hu2022lora} at 196 tokens on a 448 input (AdamW, learning rate $10^{-3}$, weight decay 0.01, batch size 128, 10 epochs), feeding token centers directly to RoPE (\cref{sec:dino_details}).
\subsection{Controlled Comparisons}
\label{sec:gain}

\cref{tab:isolate} isolates one factor at a time on DeiT-Ti and DeiT-S: whether scores adapt, how many source pixels are read, parameter count, and whether rows share column boundaries.

\begin{table}[t]
  \centering
  \small
  \caption{Controls on DeiT-Ti and DeiT-S (196 tokens). Check rows run the pipeline with uniform scores and are trained like every other row; every other row changes one factor. DeiT-Ti rows use the MobileNetV3-S scorer (1.32G), frozen unless trained jointly.}
  \label{tab:isolate}
  \begin{tabular}{@{}lc@{}}
    \toprule
    Setting & Top-1 (\%) \\
    \midrule
    DeiT-Ti baseline, no scorer & 72.2 \\
    Check: scorer present, output forced uniform & 72.2 \\
    Check: EquiTok pipeline, 224 source, uniform & 72.2 \\
    Check: EquiTok pipeline, 448 source, uniform & 72.2 \\
    Standard DeiT-Ti, 448 input, patch 32 & 72.0 \\
    EquiTok pipeline, 224 source, adaptive & 73.2 (+1.0) \\
    EquiTok pipeline, 448 source, adaptive & 73.8 (+1.6) \\
    EquiTok-Grid (separable warp) & 73.1 (+0.9) \\
    Extractor trained jointly & 73.9 (+1.7) \\
    \midrule
    DeiT-S baseline, dim 384, 22M & 79.8 \\
    DeiT-S dim 366 + EquiTok, 22M & 80.4 (+0.6) \\
    DeiT-S dim 384 + EquiTok, 24M & 80.6 (+0.8) \\
    \bottomrule
  \end{tabular}
\end{table}

\begin{figure}[t]
  \centering
  \includegraphics[width=\linewidth]{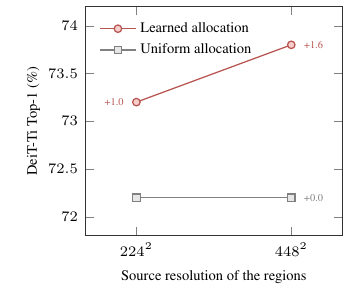}
  \caption{Pixels versus allocation at 196 tokens; the backbone receives 50,176 pixels in every case. A $448 \times 448$ source adds nothing to the uniform grid, while learned allocation gains +1.0 on the baseline's own $224 \times 224$ source and +1.6 on the $448 \times 448$ one.}
  \label{fig:pixels}
\end{figure}

\paragraph{Pixels versus allocation.} With uniform scores the tokenizer reduces to the fixed grid (\cref{prop:quantile}(iii)), and the three check rows, keeping the scorer with uniform output or running the full EquiTok pipeline on a 224 or 448 source, all return the 72.2\% baseline, verifying that neither the scorer's presence nor the resampling path alters accuracy without adaptive scores.

\paragraph{Topology, scorer, and parameters.} The EquiTok-Grid row serves as the saliency-warp comparison under our recipe: inverting the two marginal CDFs, the separable warp that TASN applies to the image, approximates warping the source and patchifying it under the same scorer and token budget, gaining +0.9. EquiTok-Flow gains +1.6, so letting each row choose its own column boundaries, which no separable warp can express, contributes a further +0.7. The frozen ImageNet-pretrained MobileNetV3 extractor of \cref{sec:scorer} is the only pretrained component, and every FLOPs figure includes it; training the extractor jointly moves DeiT-Ti only from 73.8\% to 73.9\%. On DeiT-S, narrowing the backbone from dimension 384 to 366 matches the baseline's 22M parameter budget, retaining +0.6 of the +0.8 gain.

\begin{figure}[t]
  \centering
  \includegraphics[width=\linewidth]{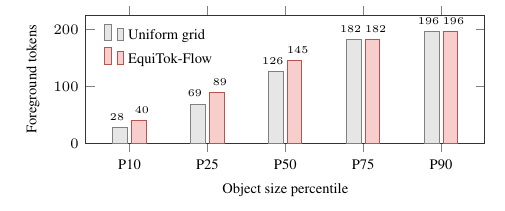}
  \caption{Foreground tokens per image, out of 196, on ImageNet-1K validation, grouped by percentile of object size (DeiT-S + EquiTok-Flow, 448 input; a token is foreground if its center lies in the ILSVRC box). The surplus over the uniform grid grows as objects shrink and vanishes when the object fills the image. Object size percentile (EquiTok / uniform grid): P10 (40 / 28), P25 (89 / 69), P50 (145 / 126), P75 (182 / 182), P90 (196 / 196).}
  \label{fig:fgstats}
\end{figure}

\begin{figure}[t]
  \centering
  \includegraphics[width=\linewidth]{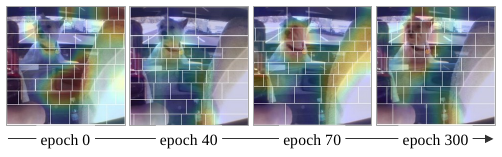}
  \caption{Learned score map and patch boundaries at different training epochs. The model progressively learns to focus on the salient object.}
  \label{fig:training_dynamics}
\end{figure}

\paragraph{What the scorer learned.} Without box or saliency labels, score maps sharpen progressively during training (\cref{fig:training_dynamics}). With official ILSVRC boxes on ImageNet-1K validation (\cref{fig:fgstats}), DeiT-S + EquiTok-Flow (448 input) places 131 tokens on the foreground on average, against 119 for the uniform grid. Foreground tokens have 66\% of the background's mean area, so the foreground receives 51\% higher token density at an unchanged token count, and 87.5\% of images get at least as many foreground tokens as the grid. The relative surplus grows as objects shrink (\cref{fig:fgstats}), rising from +15\% at the median object size (145 vs.\ 126 tokens) to +43\% at the 10th percentile (40 vs.\ 28), and vanishes when the object fills the frame.

\begin{figure*}[t]
  \centering
  \includegraphics[width=0.88\textwidth]{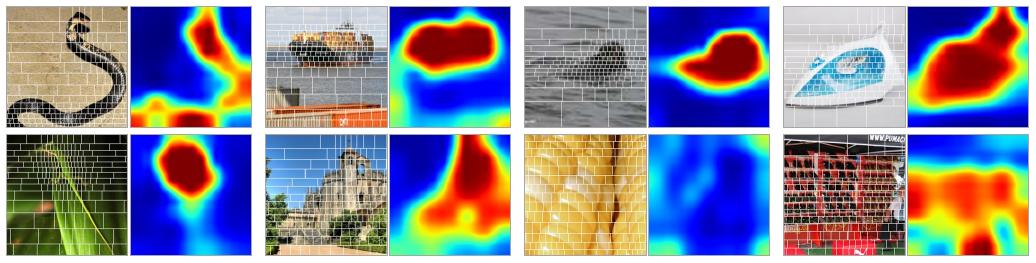}
  \caption{Partitions (left of each pair) and learned score maps (right) produced by EquiTok. The first six pairs are ImageNet-1K validation images: tokens concentrate on the object wherever it lies, off center, elongated, or at the top of the frame. On a texture without a foreground (bottom row, third pair) the score map is nearly flat and the partition returns to a near-uniform grid; in a scene crowded with small objects (last pair) the tokens gather on the region of interest.}
  \label{fig:qual}
\end{figure*}

\subsection{Trading Allocation for Compute}
\label{sec:recipe}

Both the uniform grid and EquiTok receive the same long-sequence fine-tuning ($\dag$; \cref{sec:setup}): with at most half the tokens, EquiTok comes within 0.1 of each fine-tuned grid or exceeds it. The operating point can be chosen at test time, as one fine-tuned DeiT-S checkpoint is evaluated at non-square budgets of 288 and 392 tokens and, fed the original 196 tokens, is only 0.2\% below its pre-fine-tuning accuracy.

\begin{table}[t]
  \centering
  \small
  \caption{Accuracy, compute, and measured throughput (RTX 3090, batch size 512). $\dag$ denotes the same long-sequence fine-tuning.}
  \label{tab:same_recipe}
  \setlength{\tabcolsep}{3pt}
  \resizebox{\linewidth}{!}{%
  \begin{tabular}{@{}lccccc@{}}
    \toprule
    Model & Params & Tokens & FLOPs & Top-1 (\%) & Img/s \\
    \midrule
    DeiT-S (standard) & 22M & 196 & 4.61G & 79.8 & - \\
    DeiT-S (standard) + EquiTok & 24M & 196 & 4.84G & 80.6 & - \\
    DeiT-S$^\dag$ & 22M & 576 & 15.5G & 81.6 & 325 \\
    DeiT-S$^\dag$ + EquiTok & 24M & 288 & 7.2G & 81.5 & \textbf{629} \\
    DeiT-S$^\dag$ + EquiTok & 24M & 392 & 10.1G & \textbf{81.8} & 448 \\
    DeiT-B (standard) & 86M & 196 & 17.5G & 81.8 & 262 \\
    \midrule
    Vim-S$^\dag$ & 26M & 784 & 19.6G & 81.6 & - \\
    Vim-S$^\dag$ + EquiTok & 29M & 392 & 10.9G & \textbf{82.2} & - \\
    Vim-B (standard) & 98M & 196 & 19.9G & 81.9 & - \\
    \midrule
    VideoMamba-Ti$^\dag$ & 7M & 1296 & 7.11G & 79.6 & - \\
    VideoMamba-Ti$^\dag$ + EquiTok & 8M & 392 & 2.24G & \textbf{79.7} & - \\
    \bottomrule
  \end{tabular}}
\end{table}

Because the output is a regular, fixed-length tensor, FLOP savings translate into hardware speed: measured throughput rises to 629 img/s (1.94$\times$) and 448 img/s (1.38$\times$).

The same trade-off holds on state-space backbones. On Vim-S$^\dag$, EquiTok with 392 tokens reaches 82.2\%, beating the 784-token grid (81.6\%, +0.6) at 56\% of its FLOPs; on VideoMamba-Ti$^\dag$, 392 tokens reach 79.7\%, matching the 1296-token grid (79.6\%) at 31\%. For reference, \cref{tab:same_recipe} also lists DeiT-B and Vim-B with their standard 196-token recipes without long-sequence fine-tuning: at 392 tokens, DeiT-S$^\dag$ + EquiTok (24M) matches DeiT-B (86M, 81.8\%) at 58\% of its FLOPs and 1.71$\times$ its throughput, and Vim-S$^\dag$ + EquiTok (29M, 82.2\%) exceeds Vim-B (98M, 81.9\%) at 55\% of its FLOPs.

\subsection{Transfer Beyond ImageNet Classification}
\label{sec:transfer}

\begin{table}[t]
  \centering
  \small
  \caption{Transfer beyond ImageNet classification (Top-1; mIoU for ADE20k).}
  \label{tab:transfer}
  \setlength{\tabcolsep}{2.5pt}
  \resizebox{\linewidth}{!}{%
  \begin{tabular}{@{}llccl@{}}
    \toprule
    Setting & Backbone & Tokens & Baseline & + EquiTok \\
    \midrule
    SSv2 & VideoMamba-Ti & 1568$\to$784 & 63.2 & 63.7 (+0.5) \\
    Kinetics-400 & VideoMamba-Ti & 1568 & 76.9 & 77.3 (+0.4) \\
    CUB-200-2011 probe & DeiT-S & - & 75.4 & 76.2 (+0.8) \\
    ADE20k, UPerNet & Swin-T & - & 44.5 & 45.0 (+0.5) \\
    \bottomrule
  \end{tabular}}
\end{table}

\paragraph{Video.} Following \cref{sec:video}, the image-trained scorer is used with no video-specific training, applied to adjacent-frame feature differences of stacked frames (\cref{tab:transfer}). On the motion-reliant SSv2~\cite{goyal2017something} benchmark, EquiTok halves the tokens with 41\% fewer GFLOPs while raising VideoMamba-Ti accuracy (+0.5). At equal tokens on the more scene-centric Kinetics-400~\cite{carreira2017quo}, it gains +0.4.

\paragraph{Fine-grained and dense tasks.} On a CUB-200-2011~\cite{wah2011cub} linear probe, DeiT-S with EquiTok gains +0.8. For ADE20k~\cite{zhou2017ade20k} segmentation with UPerNet~\cite{xiao2018upernet} on Swin-T~\cite{liu2021swin}, EquiTok-Grid preserves the 2D lattice needed by windowed attention and patch merging (\cref{sec:2d}), lifting a strong multi-scale baseline from 44.5 to 45.0 mIoU. On frozen backbones, where only the task head is trained so that the probe shows what each tokenization makes available without further adaptation, EquiTok-Flow beats both the fixed grid and EquiTok-Grid (\cref{sec:dense_probe}): 64.5 against 61.4 and 62.7 mIoU on VOC~\cite{everingham2010voc} segmentation, 0.918 against 0.932 and 0.937 RMSE on NYU~\cite{silberman2012nyu} depth, and 42.3 against 35.0 and 41.1 mAP on VOC detection, so per-row boundaries help where every pixel is predicted. The probes use DeiT-Ti with a pixel-level linear head on VOC 2012, a linear head on NYU depth, and Plain-DETR~\cite{lin2023plaindetr} on VOC 2007 detection.

\subsection{Comparison with Other Ways of Adapting Tokens}
\label{sec:compare}

\begin{table}[t]
  \centering
  \small
  \caption{Reported operating points of in-network token reduction and adaptive tokenization (top) and of EquiTok (bottom). Competing token counts are dynamic except for ToMe; EquiTok rows follow the protocol of \cref{sec:setup}, and $\dag$ marks the long-sequence checkpoint of \cref{sec:recipe}.}
  \label{tab:dynamic_comparison}
  \setlength{\tabcolsep}{3pt}
  \begin{tabular}{@{}llccc@{}}
    \toprule
    Method & Backbone & Tokens & FLOPs & Top-1 (\%) \\
    \midrule
    A-ViT & DeiT-Ti & dyn. & 0.8G & 71.0 \\
    SPFormer-T & - & - & 1.3G & 73.6 \\
    ToMe $r{=}16$ & DeiT-S & $\sim$131 & 2.30G & 79.1 \\
    ToMe $r{=}13$ & DeiT-S & $\sim$143 & 2.71G & 79.4 \\
    MSViT & DeiT-S & dyn. & 3.3G & 78.8 \\
    ToMe $r{=}8$ & DeiT-S & $\sim$164 & 3.43G & 79.7 \\
    A-ViT & DeiT-S & dyn. & 3.6G & 78.6 \\
    DynamicViT & DeiT-S & dyn. & 7.0G & 80.3 \\
    DynamicViT & DeiT-B & dyn. & 11.2G & 81.3 \\
    IA-RED$^2$ & DeiT-B & dyn. & 11.8G & 80.3 \\
    $\partial$HT & DeiT-S & variable & - & 80.0 \\
    \midrule
    EquiTok & DeiT-Ti & 121 & 0.8G & 71.8 \\
    EquiTok & DeiT-Ti & 196 & 1.32G & 73.8 \\
    EquiTok & DeiT-S & 144 & 3.6G & 79.9 \\
    EquiTok & DeiT-S & 196 & 4.84G & 80.6 \\
    EquiTok$^\dag$ & DeiT-S & 288 & 7.2G & 81.5 \\
    EquiTok$^\dag$ & DeiT-S & 392 & 10.1G & 81.8 \\
    \bottomrule
  \end{tabular}
\end{table}

\cref{tab:dynamic_comparison} lists reported operating points, not a ranking under one protocol: competitors follow their own recipes, EquiTok rows read a 448 source, and the 288- and 392-token rows come from the checkpoint of \cref{sec:recipe}. The controlled evidence is in \cref{tab:isolate,tab:same_recipe}. Against training-free ToMe, EquiTok is on par at matched compute.

The closest, most recent competitors are the 2025 tokenizers $\partial$HT~\cite{aasan2025dht} and SPFormer~\cite{mei2025spformer}, differing from EquiTok mainly in their interface. On DeiT-S, ragged variable-length outputs reduce $\partial$HT (80.0\%) to 0.40$\times$ baseline throughput, whereas EquiTok (80.6\%) keeps a fixed-length sequence at 0.95$\times$. At 1.32G on DeiT-Ti, EquiTok reaches 73.8\% with an unchanged backbone against 73.6\% for the redesigned SPFormer-T (1.3G).

\subsection{Cost and Limitations}
\label{sec:cost}

\begin{table}[t]
  \centering
  \small
  \caption{End-to-end cost of EquiTok on an RTX 3090 at batch size 128.}
  \label{tab:cost}
  \setlength{\tabcolsep}{3pt}
  \resizebox{\linewidth}{!}{%
  \begin{tabular}{@{}ll@{}}
    \toprule
    Item & Baseline $\to$ EquiTok \\
    \midrule
    DeiT-S inference throughput & 1110.5$\to$1053.2 img/s ($-$5.2\%) \\
    DeiT-S inference latency & 115.3$\to$121.5 ms (+6.2 ms) \\
    DeiT-Ti training peak memory & 4824$\to$4844 MB (+0.4\%) \\
    DeiT-Ti training throughput & 1084.5$\to$964.2 img/s ($-$11.1\%) \\
    \bottomrule
  \end{tabular}}
\end{table}

\paragraph{Cost.} At an unchanged 196-token budget (\cref{tab:cost}), EquiTok lowers DeiT-S inference throughput by 5.2\% (+6.2 ms per batch of 128) and DeiT-Ti training throughput by 11.1\%, while adding 0.4\% to peak memory. Inside the tokenizer, the scoring network accounts for 76.3\% of the time, dynamic sampling for 11.1\%, projection for 6.4\%, and the quantile inversion for 1.4\%. All results use MobileNetV3 layers and stay within 7\% of baseline FLOPs at 196 tokens.
\paragraph{Limitations.} Redistributing a budget cannot create a larger one (\cref{sec:challenging}): when small objects crowd the scene, both EquiTok and the baseline misclassify at 196 tokens, though EquiTok still concentrates tokens on the region of interest. EquiTok-Flow globally allocates a fixed token budget across adaptive rows, setting the count per call (fixed across images). Allocation inherits the frozen extractor's supervised ImageNet features, and because the backbone receives a token's center without its extent, large background tokens reach it only as coarse $16\times16$ summaries.

\section{Conclusion}
\label{sec:conclusion}

EquiTok replaces equal-area patches with equal-importance tokens via quantile CDF inversion, keeping sequence length fixed with closed-form boundary gradients. Across all tested backbones, it raises fixed-budget accuracy, controlling for source pixels and parameters, and cuts compute with measured speedups under the same fine-tuning recipe. Video and segmentation transfer extends gains beyond image classification. Spatially allocating a fixed token budget offers a design axis complementary to model scaling.

{
    \small
    \bibliographystyle{ieeenat_fullname}
    \bibliography{refs}
}

\clearpage
\setcounter{page}{1}
\maketitlesupplementary
\appendix

\section{Discussion and Future Work}
\label{sec:future_work}

\paragraph{Multimodal and generative front ends.} Large multimodal models and generative models consume long visual sequences, so their inference cost scales directly with token count. Because EquiTok keeps the flat-sequence interface, it can be placed in front of such systems without changing them, which is the most direct next step.

\paragraph{Domain-specific scoring.} The scorer's feature extractor is a lightweight CNN, and only its head is trained with the backbone. In medical or satellite imagery, what counts as an informative region is domain-specific, and adapting the scorer on task data is a natural way to raise the gain further.

\paragraph{Budgets that vary across images.} EquiTok currently fixes the token count per call and redistributes it within each image. Since a trained model already accepts non-square counts such as 288 and 392, the count itself could be chosen per image, giving hard images more tokens and easy ones fewer.

\paragraph{Hierarchical backbones.} EquiTok-Flow targets flat-sequence backbones, while EquiTok-Grid already improves Swin on ADE20k. Tokenizers designed together with the merging schedule of hierarchical models are a promising direction.

\section{Additional Experiments and Analysis}
\label{sec:additional_exp}

\subsection{Ablation on Input Resolution}
\label{sec:res_ablation}

Each token is resampled to a fixed $16 \times 16$ patch regardless of source resolution, so at the standard budget the backbone always receives $196 \times 256 = 50{,}176$ pixels; the source resolution only sets how finely region boundaries and region contents are read. \cref{tab:isolate} and \cref{fig:pixels} separate the two factors on DeiT-Ti. With uniform scores, a $224 \times 224$ or a $448 \times 448$ source gives the same 72.2\%, and a standard DeiT-Ti reading a $448 \times 448$ input with $32 \times 32$ patches gives 72.0\%. With adaptive scores, a model trained on a $224 \times 224$ source reaches 73.2\% and one trained on a $448 \times 448$ source 73.8\%. All other EquiTok results on DeiT in the main paper read a $448 \times 448$ source.

\subsection{Impact of the Scoring Network}
\label{sec:scorer_choice}

\cref{tab:ablation_scorer} varies the scorer's feature extractor on DeiT-Ti. Every choice improves on the baseline. Larger extractors set boundaries from richer features and help more, but they also cost more: EfficientNet-B0 nearly doubles the FLOPs of DeiT-Ti. The main paper therefore uses MobileNetV3 layers throughout.

\begin{table}[t]
  \centering
  \small
  \caption{Impact of the scoring network architecture on DeiT-Ti.}
  \label{tab:ablation_scorer}
  \begin{tabular}{@{}lcl@{}}
    \toprule
    Scoring Network & FLOPs (G) & Top-1 (\%) \\
    \midrule
    w/o (Baseline) & 1.26 & 72.2 \\
    MobileNetV3-S~\cite{howard2019mobilenetv3} & 1.32 & 73.8 (+1.6) \\
    MnasNet & 1.37 & 74.0 (+1.8) \\
    SqueezeNet & 1.54 & 74.3 (+2.1) \\
    EfficientNet-B0 & 2.41 & 75.1 (+2.9) \\
    \bottomrule
  \end{tabular}
\end{table}

\subsection{Ablation on Training Strategy}
\label{sec:train_strategy}

We compared two training configurations for the scoring module: updating only the scoring head, versus updating both the feature extractor and the scoring head jointly. As shown in \cref{tab:training_strategy}, joint training yields only a marginal additional gain (+0.1\%), indicating that the scoring head alone has sufficient capacity to learn effective allocation policies.

\begin{table}[t]
  \centering
  \small
  \caption{Training strategy ablation on DeiT-Ti.}
  \label{tab:training_strategy}
  \begin{tabular}{@{}lc@{}}
    \toprule
    Strategy & Top-1 (\%) \\
    \midrule
    Baseline & 72.2 \\
    EquiTok (scoring head trained) & 73.8 (+1.6) \\
    EquiTok (scoring head + extractor trained) & 73.9 (+1.7) \\
    \bottomrule
  \end{tabular}
\end{table}

\subsection{Statistical Analysis of Spatial Token Allocation}
\label{sec:token_statistics}

For each ImageNet-1K validation image, we run a forward pass with DeiT-S + EquiTok-Flow at 448 input resolution and extract the spatial rectangular coordinates of all 196 tokens. Tokens are classified as foreground or background based on whether their center falls inside the official ILSVRC localization box.

\begin{table}[t]
  \centering
  \small
  \caption{Foreground token allocation stratified by object size (DeiT-S + EquiTok-Flow, ImageNet-1K val).}
  \label{tab:token_allocation_stats}
  \setlength{\tabcolsep}{3pt}
  \begin{tabular}{@{}lccc@{}}
    \toprule
    Object Size Percentile & EquiTok & Uniform Grid & Surplus \\
    \midrule
    P10 (smallest objects) & 40 & 28 & +12 \\
    P25 & 89 & 69 & +20 \\
    P50 (median) & 145 & 126 & +19 \\
    P75 & 182 & 182 & 0 \\
    P90 (largest objects) & 196 & 196 & 0 \\
    \bottomrule
  \end{tabular}
\end{table}

At P25 EquiTok allocates 20 extra tokens, more than one additional row of a $14 \times 14$ grid. When the object fills most of the image (P75 and above), both methods converge.

\subsection{Tokenizer Timing}
\label{sec:timing}

\cref{tab:timing} breaks down tokenizer time by stage on an RTX 3090 (batch size 128, fp32, CUDA events inside the forward pass). The end-to-end cost of the whole module is given in \cref{tab:cost}.

\begin{table}[t]
  \centering
  \small
  \caption{Share of tokenizer time by stage.}
  \label{tab:timing}
  \begin{tabular}{@{}lc@{}}
    \toprule
    Stage & Share of tokenizer \\
    \midrule
    Scoring network & 76.3\% \\
    Dynamic sampling & 11.1\% \\
    Projection & 6.4\% \\
    Row and column CDF inversion & 1.4\% \\
    \bottomrule
  \end{tabular}
\end{table}

\subsection{Details of the DINOv3 Transfer}
\label{sec:dino_details}

DINOv3~\cite{simeoni2025dinov3} is a purely self-supervised vision foundation model trained with DINO+iBOT objectives and employing RoPE positional encoding. We freeze the scoring network learned during DeiT supervised training, and fine-tune the backbone with LoRA (rank 8) at 448 input resolution with 196 tokens (AdamW, lr $= 10^{-3}$, weight decay 0.01, batch size 128, 10 epochs). EquiTok directly substitutes dynamically computed token center coordinates into the RoPE formula without modifying any frequency parameters. With uniform tokens, ViT-S (21M) reaches 80.22\% and ViT-L (300M) 85.4\%; with EquiTok they reach 80.60\% (+0.38) and 85.9\% (+0.5).

\subsection{Frozen-Backbone Dense Prediction}
\label{sec:dense_probe}

\cref{tab:dense} freezes the backbone and trains only the task head, a light protocol that shows what each tokenization makes available to a head without further adaptation.

\begin{table}[t]
  \centering
  \small
  \caption{Fixed grid vs.\ EquiTok-Grid vs.\ EquiTok-Flow under frozen backbones. VOC 2012~\cite{everingham2010voc} segmentation uses DeiT-Ti with a pixel-level linear probe; NYU depth~\cite{silberman2012nyu} uses a linear probe; VOC 2007 detection uses Plain-DETR~\cite{lin2023plaindetr}.}
  \label{tab:dense}
  \setlength{\tabcolsep}{2.5pt}
  \resizebox{\linewidth}{!}{%
  \begin{tabular}{@{}llccc@{}}
    \toprule
    Task & Metric & Fixed grid & EquiTok-Grid & EquiTok-Flow \\
    \midrule
    VOC 2012 segmentation & mIoU (\%) $\uparrow$ & 61.42 & 62.66 & \textbf{64.47} \\
    NYU depth & RMSE $\downarrow$ & 0.9322 & 0.9368 & \textbf{0.9183} \\
    VOC 2007 detection & mAP (\%) $\uparrow$ & 34.98 & 41.09 & \textbf{42.31} \\
    \bottomrule
  \end{tabular}}
\end{table}

EquiTok-Flow improves all three tasks: +3.05 mIoU, 1.5\% lower RMSE, and +7.33 mAP. Comparing EquiTok-Grid with EquiTok-Flow measures what letting each row choose its own column boundaries adds: +1.81 mIoU, 0.0185 lower RMSE, and +1.22 mAP. EquiTok-Grid alone slightly worsens depth (0.9368 vs.\ 0.9322).

\section{Experimental Setup}
\label{sec:exp_setup}

\subsection{Architecture Details}
\label{sec:arch_details}

Our EquiTok module uses a lightweight CNN to extract spatial features, from which a scoring head predicts per-location importance scores. The specific configurations are summarized in \cref{tab:appendix_architectures}.

\begin{table}[t]
  \centering
  \small
  \caption{Feature extractor configurations for various backbone models.}
  \label{tab:appendix_architectures}
  \begin{tabular}{@{}ll@{}}
    \toprule
    Model & Feature Extractor \\
    \midrule
    DeiT-Ti & MobileNetV3 Small[:11] \\
    DeiT-S & MobileNetV3 Large[:15] \\
    Vim-Ti & MobileNetV3 Small[:13] \\
    Vim-S & MobileNetV3 Large[:17] \\
    VideoMamba-Ti & MobileNetV3 Small[:13] \\
    \bottomrule
  \end{tabular}
\end{table}

\subsection{Training Configurations}
\label{sec:appendix_training}

To ensure a fair and direct comparison, our experimental setup adheres closely to the established training protocols of the baseline models. Unless otherwise specified, all models were trained using the official, publicly available configurations provided by the original authors of DeiT, Vim, VideoMamba, and Swin Transformer.

The only exception is the long-sequence fine-tuning experiments conducted on DeiT-S, used in \cref{sec:recipe}. For these specific experiments, we used the following fine-tuning hyperparameters, which can be summarized with the command-line arguments: \texttt{-{}-epochs 30 -{}-weight-decay 1e-8 -{}-lr 5e-6 -{}-warmup-epochs 0 -{}-sched step -{}-decay-rate 1}.

\section{Qualitative Analysis and Visual Comparison}
\label{sec:qualitative}

\subsection{Qualitative Analysis of Challenging Cases}
\label{sec:challenging}

Two kinds of images mark the edges of what allocation can do.

\begin{figure*}[t]
  \centering
  \begin{subfigure}[b]{0.48\textwidth}
    \centering
    \includegraphics[width=\linewidth]{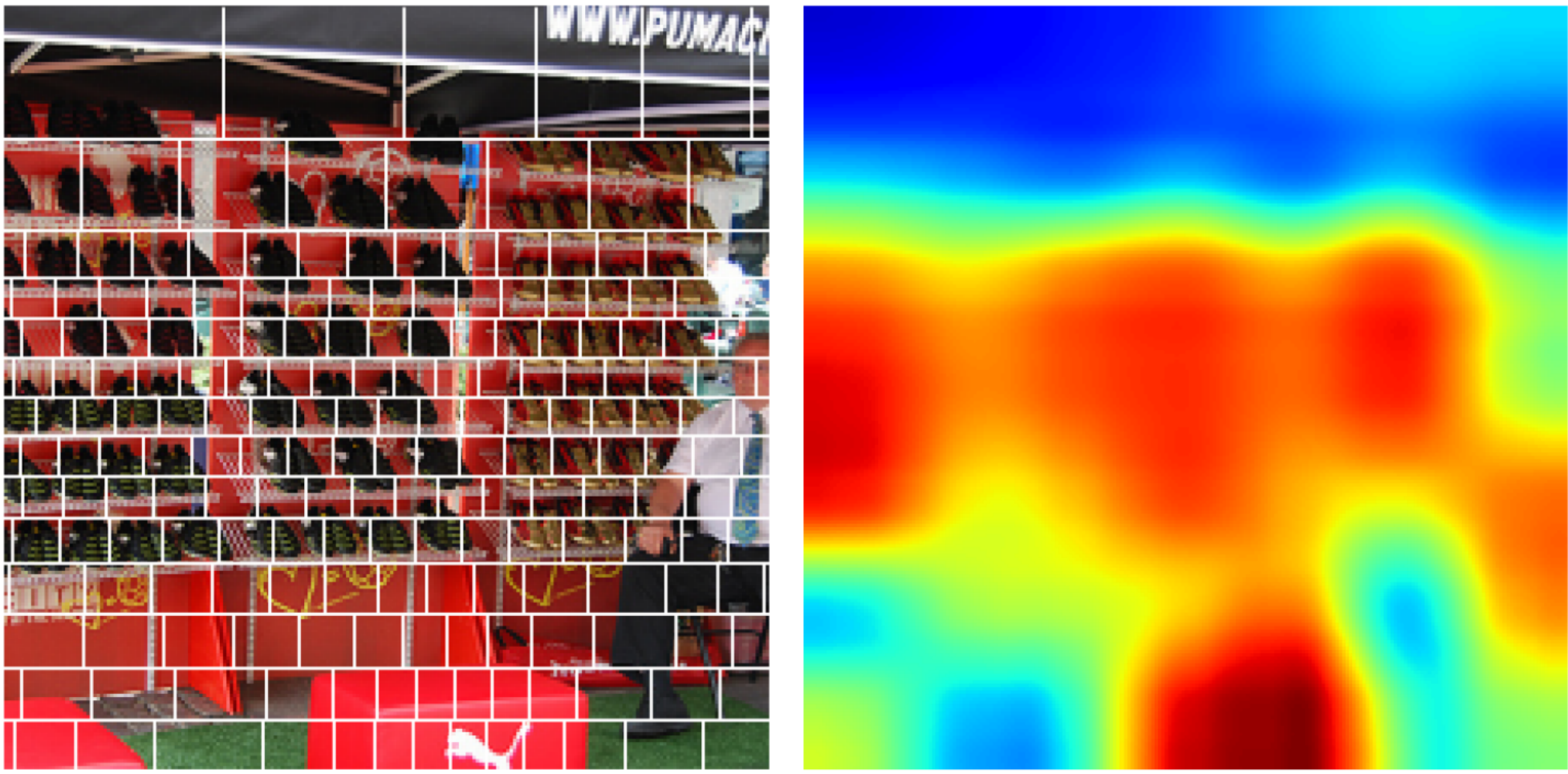}
    \caption{High-density small objects: EquiTok concentrates tokens on the region of interest.}
    \label{fig:case_difficult}
  \end{subfigure}
  \hfill
  \begin{subfigure}[b]{0.48\textwidth}
    \centering
    \includegraphics[width=\linewidth]{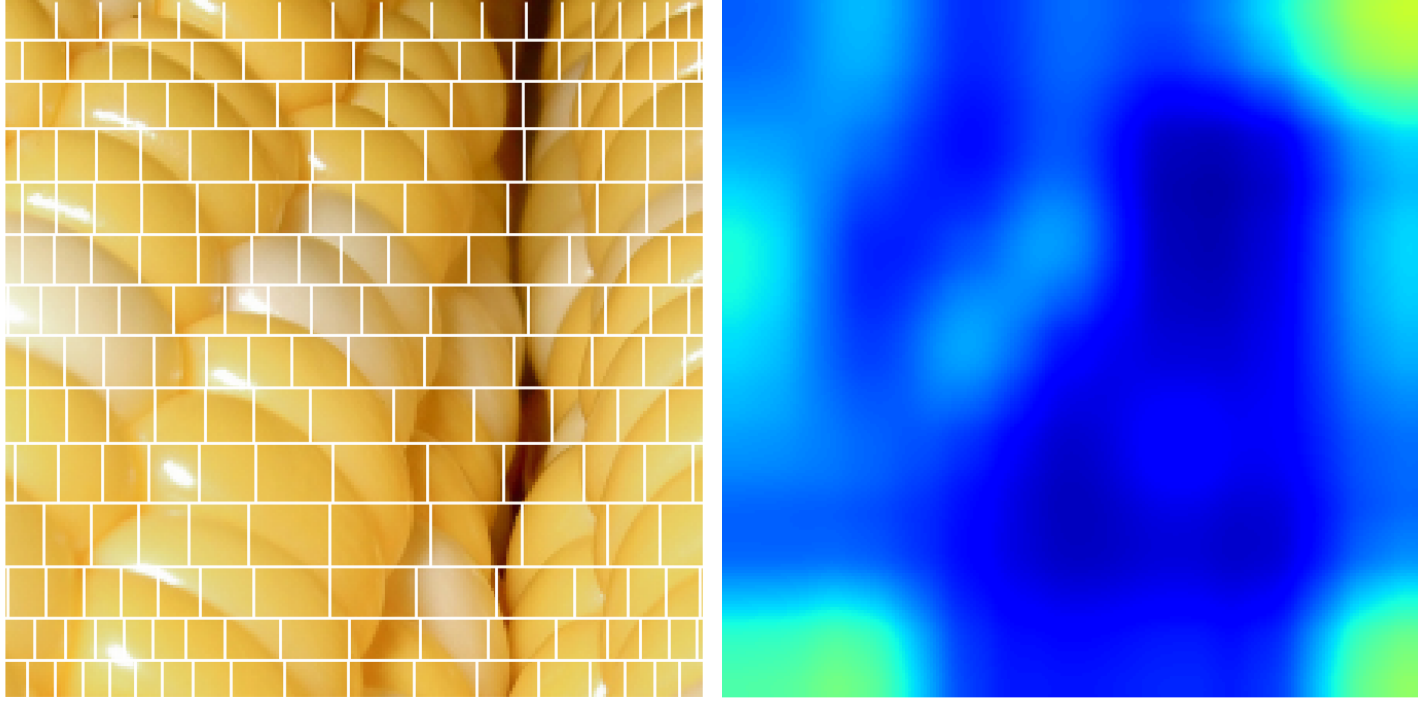}
    \caption{Uniform-content image: EquiTok reverts to a near-uniform grid.}
    \label{fig:case_simple}
  \end{subfigure}
  \caption{Qualitative comparison on two distinct input types.}
  \label{fig:qualitative_cases}
\end{figure*}

\paragraph{High-density scenes.} \cref{fig:case_difficult} contains many densely packed small objects. At 196 tokens both the baseline and EquiTok misclassify it, although EquiTok does place its tokens on the region of interest: when every region matters, redistributing a fixed budget cannot create the resolution the scene needs.

\paragraph{Uniform-content images.} \cref{fig:case_simple} is a global texture with no distinct foreground. The scorer produces a near-uniform map, and EquiTok falls back to a near-uniform grid, as \cref{prop:quantile}(iii) predicts for uniform scores, so EquiTok behaves like the grid when there is nothing to allocate toward.

\subsection{Qualitative Analysis of Partitioning}
\label{sec:partition_vis}

\begin{figure}[t]
  \centering
  \includegraphics[width=\linewidth]{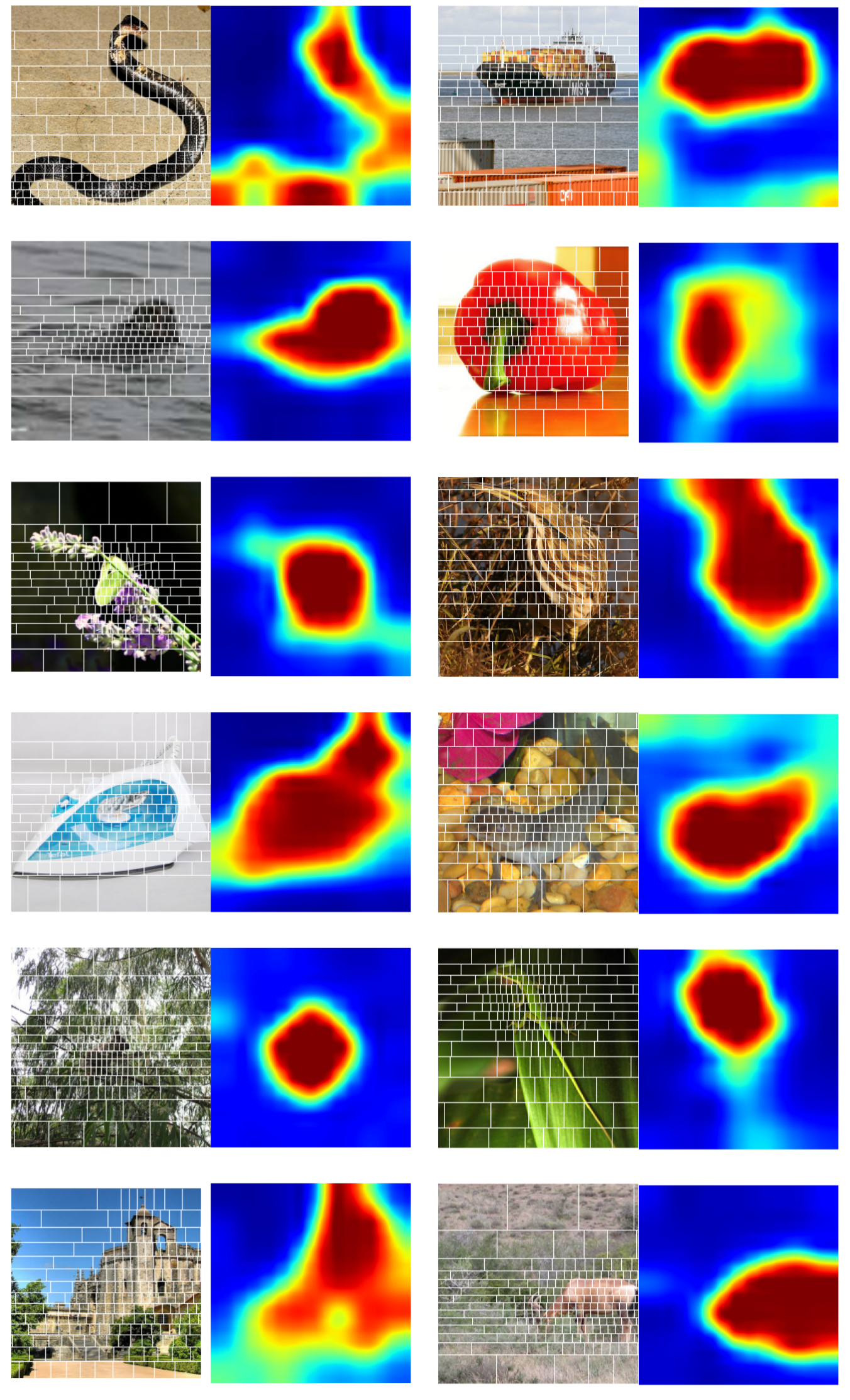}
  \caption{Partition examples produced by our EquiTok model (Part 1).}
  \label{fig:appendix_vis1}
\end{figure}

\begin{figure}[t]
  \centering
  \includegraphics[width=\linewidth]{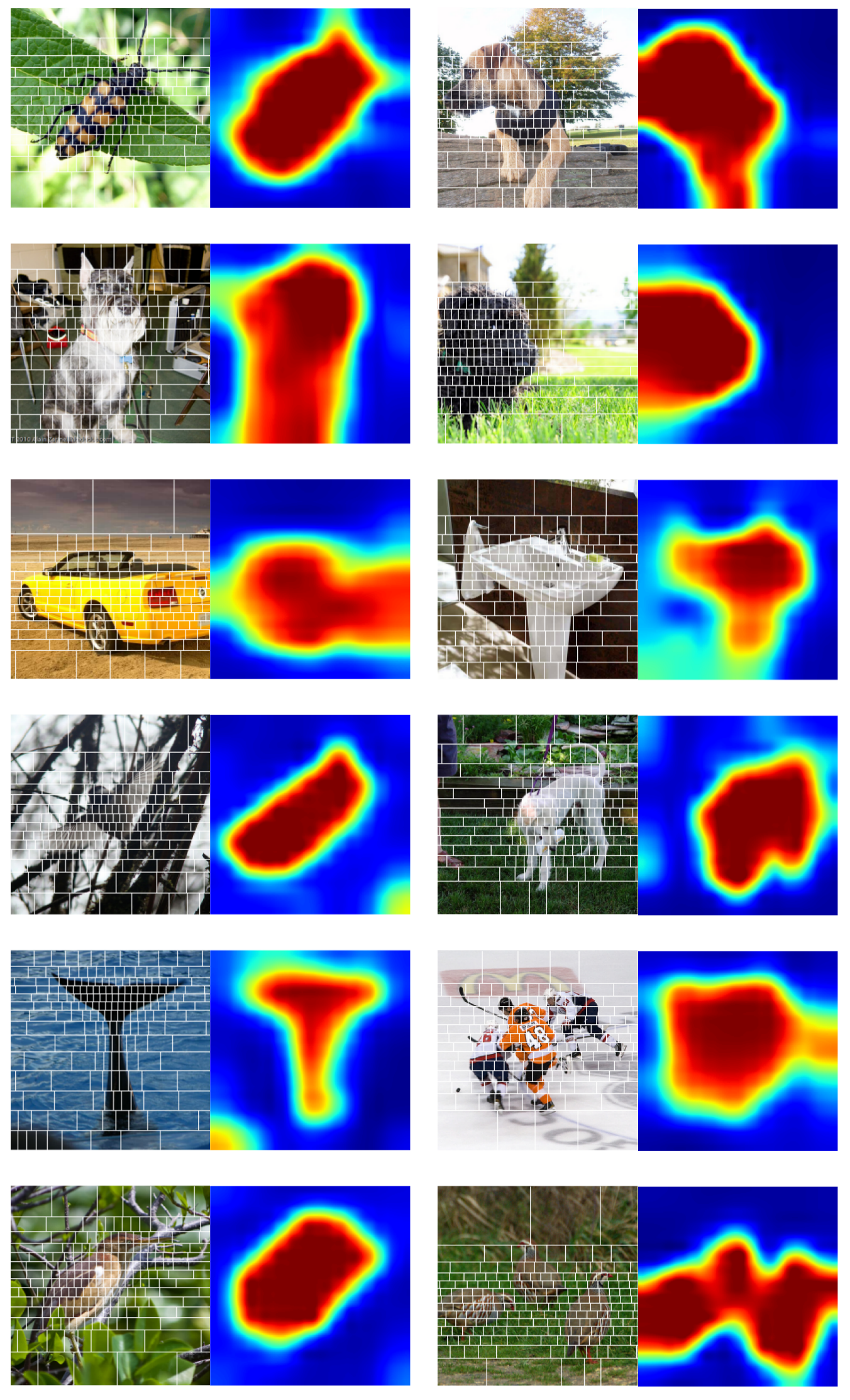}
  \caption{Partition examples produced by our EquiTok model (Part 2).}
  \label{fig:appendix_vis2}
\end{figure}

To provide a more intuitive understanding of EquiTok's behavior, we present additional partitioning visualizations on images from the ImageNet-1K validation set in \cref{fig:appendix_vis1,fig:appendix_vis2}. These examples further demonstrate that EquiTok learns to allocate a denser token budget to information-rich areas, such as object contours and complex textures, while merging low-information background regions into larger patches.

\subsection{Partitioning Strategy Comparison}
\label{sec:appendix_strategy_comparison}

\begin{figure}[t]
  \centering
  \includegraphics[width=\linewidth]{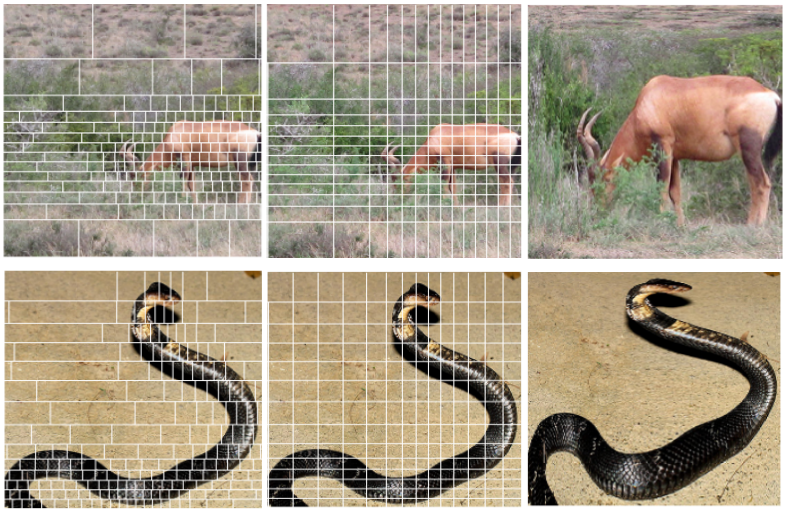}
  \caption{A visual comparison of partitioning strategies. \textbf{Left:} Our main EquiTok-Flow method. \textbf{Middle:} The grid-preserving EquiTok-Grid method. \textbf{Right:} A visualization simulating the model's input for the EquiTok-Grid method.}
  \label{fig:appendix_strategy_comparison_viz}
\end{figure}

\cref{fig:appendix_strategy_comparison_viz} provides a visual comparison of the two partitioning strategies. The EquiTok-Grid method (middle) adapts patch sizes but is constrained to a fixed row-column structure. In contrast, our main EquiTok-Flow method (left) mitigates this issue. Because each row can have independent column boundaries, tokens can concentrate in the most salient regions without the constraint that all rows share identical column partitions.

\section{Method Details}
\label{sec:method_details}

\subsection{Architectural Overview}
\label{sec:overview}

\begin{figure}[t]
  \centering
  \includegraphics[width=\linewidth]{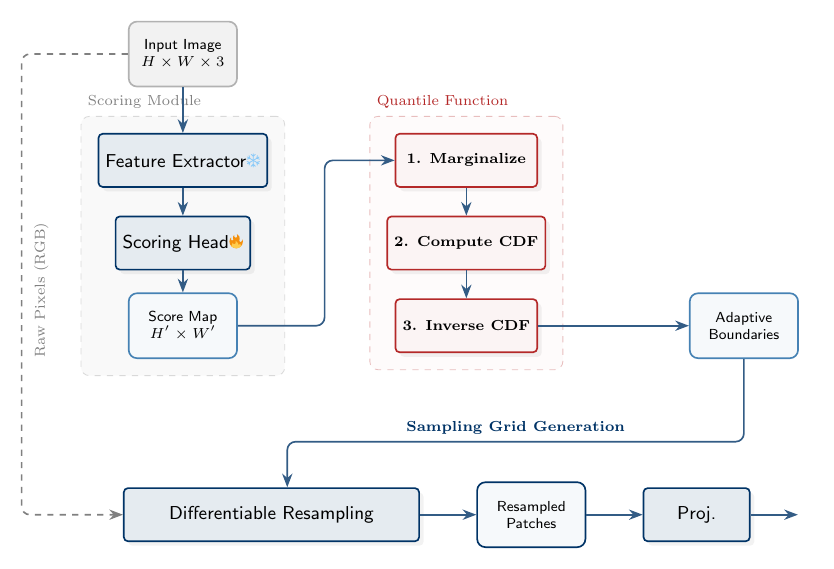}
  \caption{\textbf{Detailed Architectural Overview of EquiTok.} The pipeline consists of a control stream (top) for boundary computation and a data stream (bottom/left bypass) for feature preservation.}
  \label{fig:arch}
\end{figure}

To provide a comprehensive understanding of the EquiTok framework, we present a detailed architectural diagram in \cref{fig:arch}. The system operates as a dual-stream pipeline, ensuring that the content-aware partitioning is driven by high-level semantics while the final representation preserves low-level texture details.

The data flow proceeds through three key stages:
\begin{enumerate}[leftmargin=*,itemsep=1pt,topsep=2pt]
  \item \textbf{Scoring Module (Control Stream):} The input image is processed by a lightweight CNN feature extractor followed by a trainable scoring head. This module generates a low-resolution Score Map representing the spatial information density.
  \item \textbf{Differentiable Quantile Function (Algorithm):} The score map is converted into a probability distribution. We sequentially apply marginalization, CDF computation, and the inverse CDF operation. This process is differentiable and outputs the adaptive partition boundaries.
  \item \textbf{Differentiable Resampling (Execution):} The computed boundaries define a non-uniform grid. The Differentiable Resampling module takes two inputs: the generated grid coordinates and the raw pixel stream (which bypasses the scoring network). It extracts content-aware patches via bilinear interpolation. Finally, these patches are linearly projected and added with positional embeddings to form the final sequence of tokens.
\end{enumerate}

\subsection{Mathematical Formalism and Proofs}
\label{sec:proofs}

Given a 1D discrete probability distribution $S = \{s_0, s_1, \dots, s_{L-1}\}$, where $\sum_{i=0}^{L-1} s_i = 1$ and $s_i > 0$, we aim to find boundary points $\{x_1, x_2, \dots, x_{N-1}\}$ at target cumulative probabilities $q_k = k/N$.

\paragraph{From Discrete PDF to Piecewise-Linear CDF.} We model $S$ as a piecewise-constant function $f(x) = s_{\lfloor x \rfloor}$ over $[0, L)$. The CDF $C(x) = \int_0^x f(t)\,dt$ is continuous and piecewise-linear, with $C(j) = \sum_{i=0}^{j-1} s_i$ at integer points ($C(0) = 0$) and
\begin{equation*}
  C(x) = C(j) + (x - j) \cdot s_j \quad \text{for } x \in [j, j+1).
\end{equation*}

\paragraph{Evaluating the Inverse CDF.} Because $C$ is continuous, piecewise-linear, and strictly increasing, its inverse $C^{-1}$ is continuous and piecewise-linear. On the segment where $C(j) \le q_k < C(j+1)$,
\begin{equation}
  x_k = j + \frac{q_k - C(j)}{s_j}.
  \label{eq:final_quantile}
\end{equation}

\paragraph{Proof of \cref{prop:quantile}.} (i) By definition of the inverse, $C(x_k) - C(x_{k-1}) = q_k - q_{k-1} = 1/N$, which is the mass of $[x_{k-1}, x_k)$. (ii) $C$ is strictly increasing because every $s_i > 0$, so $q_{k-1} < q_k$ implies $x_{k-1} < x_k$; with $x_0 = 0$ and $x_N = L$ the intervals tile $[0, L)$. (iii) With $s_i = 1/L$ we have $C(j) = j/L$, and Equation~\ref{eq:final_quantile} gives $x_k = j + (k/N - j/L)L = kL/N$. (iv) Inside a segment, Equation~\ref{eq:final_quantile} is a rational function of the scores. Differentiating with $C(j) = \sum_{i<j} s_i$ gives $\partial x_k/\partial s_i = -1/s_j$ for $i < j$ and $\partial x_k/\partial s_j = -(q_k - C(j))/s_j^2 = -(x_k - j)/s_j$, while scores with $i > j$ do not appear. Gradients with respect to raw scores additionally pass through the sum-to-one normalization.

\paragraph{Proof of \cref{prop:nolossy}.} For integers $0 = b_0 < b_1 < \dots < b_N = L$, the scores $s_i = 1/(N(b_k - b_{k-1}))$ for $b_{k-1} \le i < b_k$ are positive and sum to 1; each block $[b_{k-1}, b_k)$ carries mass $1/N$, so $C(b_k) = k/N$ and Equation~\ref{eq:final_quantile} returns $x_k = b_k$.

\paragraph{Differentiability.} Equation~\ref{eq:final_quantile} is composed of addition, subtraction, division, and summation. The interval selection step identifies which linear segment of the CDF contains the target quantile, and within each segment the boundary is an analytic function of the scores. Because the CDF is continuous and monotonically increasing, the selected segment is locally stable under small perturbations of the input distribution. This piecewise-linear structure is analogous to ReLU activations and is handled natively by automatic differentiation frameworks.

\subsection{Algorithm Pseudocode}
\label{sec:pseudo}

To enhance clarity and facilitate reproducibility, we present detailed pseudocode for our main EquiTok (EquiTok-Flow) algorithm in \cref{alg:dart_pseudocode}.

\begin{figure*}[t]
\small
\begin{verbatim}
def EquiTok_tokenizer(x, scoring_net, pos_embed, N_h=14, N_w=14):
    N_total = N_h * N_w
    # 1. Generate 2D Probability Distribution from scores
    score_map = scoring_net(x)
    prob_map_2d = normalize_scores(score_map)  # sigmoid + sum-to-1
    initial_pdf = prob_map_2d.flatten(1)

    # 2. Stage 1: y-axis marginal -> horizontal boundaries
    pdf_2d_view = initial_pdf.view(-1, H_score, W_score)
    marginal_prob_y = pdf_2d_view.sum(dim=2)
    q_rows = torch.arange(1, N_h) / N_h           # interior quantiles
    y_boundaries = inverse_cdf(marginal_prob_y, q_rows)
    row_heights = torch.diff(y_boundaries, prepend=0, append=H_score)

    # 3. Stage 2: Virtually flatten rows -> all token boundaries
    resampled_pdf = resample_1d_by_grid(initial_pdf, grid=row_heights)
    resampled_pdf /= resampled_pdf.sum(dim=-1, keepdim=True)
    q_all = torch.arange(1, N_total) / N_total
    final_edges = inverse_cdf(resampled_pdf, q_all)

    # 4. Dynamic patch sampling from original image
    patches = dynamic_image_patch_sample(x, row_heights, final_edges, (16,16))

    # 5. Project patches + transformed positional embeddings
    tokens = proj(patches)
    final_pos_embed = transform_pos_embed(pos_embed, row_heights, final_edges)
    return tokens + final_pos_embed
\end{verbatim}
\caption{Pseudocode for our main EquiTok (EquiTok-Flow) tokenizer.}
\label{alg:dart_pseudocode}
\end{figure*}

To complement the formalism in \cref{sec:proofs}, we also provide pseudocode for our differentiable quantile algorithm. \cref{fig:pseudocode_invcdf} describes the implementation used in our work. Rather than an iterative approach, it showcases a parallelized and vectorized solution that processes an entire batch of distributions simultaneously. The algorithm leverages efficient tensor operations like broadcasting to find interval indices and \texttt{gather} to retrieve the necessary values for interpolation, avoiding sequential loops, which is why this step takes only 1.4\% of tokenizer time in \cref{tab:timing}.

\begin{figure*}[t]
\small
\begin{verbatim}
def inverse_cdf(pdf, p_values, eps=1e-8):
    N, L = pdf.shape; K = p_values.shape[0]
    # 1. Compute CDF
    cumsums = torch.cumsum(pdf, dim=1)
    # 2. Find interval index for each quantile
    mask = (cumsums.unsqueeze(-1) >= p_values.view(1, 1, -1))
    j_indices = torch.argmax(mask.int(), dim=1)
    # 3. Gather interpolation values
    prev_j = torch.clamp(j_indices - 1, min=0)
    prev_area = torch.gather(cumsums, dim=1, index=prev_j)
    prev_area = torch.where(j_indices == 0, 0.0, prev_area)
    pdf_val = torch.gather(pdf, dim=1, index=j_indices)
    edge_val = j_indices.float()
    # 4. Linear interpolation
    quantiles = edge_val + (p_values.unsqueeze(0) - prev_area) / (pdf_val + eps)
    return quantiles
\end{verbatim}
\caption{Pseudocode for the parallelized, differentiable quantile computation algorithm (\texttt{inverse\_cdf}).}
\label{fig:pseudocode_invcdf}
\end{figure*}

\section{Extended Related Work: The Broader Efficiency Landscape}
\label{sec:appendix_related_work}

In the main text, we focused on methods directly related to dynamic token reduction and adaptive tokenization. Here, we broaden our scope to discuss the wider landscape of efficient Vision Transformer designs.

\paragraph{Static Efficient Architectures.} A significant body of work focuses on designing lightweight, static backbones, often utilizing Neural Architecture Search (NAS) to optimize for specific hardware constraints. Hybrid Architectures like MobileViT and EdgeViT combine CNNs with Transformers, while Pure Efficient ViTs like LeViT and EfficientFormer optimize macro-architectures for latency. However, these specialized designs diverge from the standard uniform ViT architectures that currently dominate the landscape of large-scale foundation models. In contrast, EquiTok is designed as a modular enhancement for the dominant uniform paradigm.

\paragraph{Dynamic Depth and Early Exiting.} Another prominent direction for efficiency is reducing the computational depth rather than the spatial width. Early-Exit methods allow ``easy'' samples to bypass deeper layers of the network once a confidence threshold is met. These methods reduce compute by skipping layers, whereas EquiTok reduces compute by processing fewer tokens per layer. Methodologically, EquiTok is orthogonal to these approaches.

\paragraph{Global Token Summarization.} Methods like TokenLearner and Perceiver adopt an attention-based approach to learn a small set of abstract latent tokens that summarize the global context. While highly efficient for classification tasks, these methods typically perform weighted spatial pooling, sacrificing the grid-like spatial topology required for location-sensitive tasks. EquiTok, conversely, preserves the spatial structure through region-based partitioning and coordinate-transformed positional embeddings.

\end{document}